\pdfoutput=1
\documentclass{article}

\usepackage[T1]{fontenc}
\usepackage{microtype}
\usepackage{graphicx}
\usepackage{booktabs}
\usepackage{array}
\usepackage{xcolor}
\usepackage{hyperref}

\usepackage[preprint]{icml2027}

\usepackage{amsmath}
\usepackage{amssymb}
\usepackage{amsthm}
\usepackage[capitalize,noabbrev]{cleveref}

\DeclareMathOperator{\Cov}{Cov}
\icmltitlerunning{Object-Specific Spatial Biases in Diffusion Noise}

\renewcommand{\paragraph}[1]{\vspace{0.55mm}\noindent\textbf{#1}}

\newcommand{\smalltable}{\centering\footnotesize\setlength{\tabcolsep}{0pt}\renewcommand{\arraystretch}{1.14}}
\newcolumntype{x}[1]{>{\centering\arraybackslash}p{#1pt}}
\definecolor{citecolor}{HTML}{0071BC}
\definecolor{linkcolor}{HTML}{ED1C24}
\definecolor{poscolor}{HTML}{006B66}
\definecolor{negcolor}{HTML}{B83A1B}
\newcommand{\pos}[1]{\textcolor{poscolor}{\mathbf{#1}}}
\newcommand{\negv}[1]{\textcolor{negcolor}{\mathbf{#1}}}
\hypersetup{colorlinks=true,citecolor=citecolor,linkcolor=linkcolor,urlcolor=citecolor}

\newcommand{\paperlogos}{%
  \vspace*{-0.44in}%
  \noindent\includegraphics[height=0.36in]{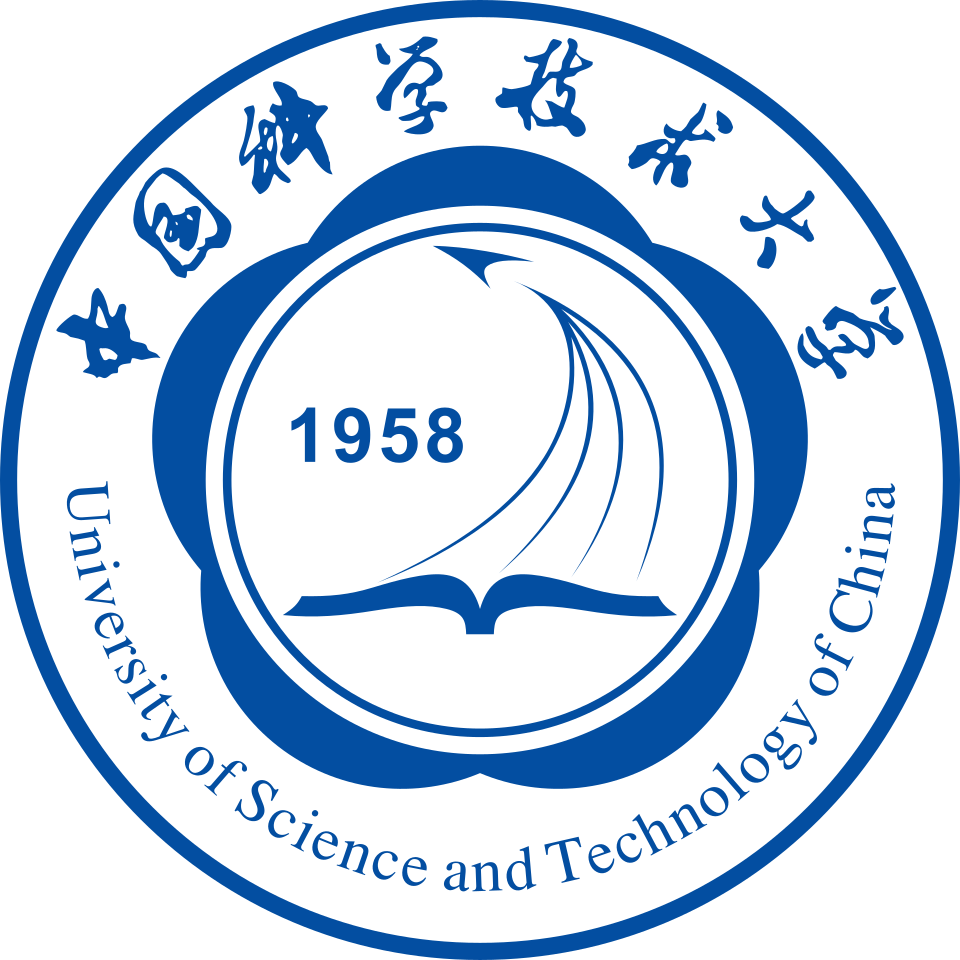}%
  \par\vspace{0.08in}%
}
\begin{document}

\twocolumn[
\paperlogos
\icmltitle{Object-Specific Spatial Biases in Diffusion Noise}

  \icmlsetsymbol{corr}{\dag}

  \vspace{-12pt}
  \begin{icmlauthorlist}
    \icmlauthor{Song Yan}{ustc}
    \icmlauthor{Wei Zhai}{ustc,corr}
    \icmlauthor{Zixun Fang}{ustc}
    \icmlauthor{Yawen Shao}{ustc} \\
    \icmlauthor{Chenfeng Wang}{ustc,liauto}
    \icmlauthor{Tao Zhang}{hust}
    \icmlauthor{Min Li}{xhri,corr}
    \icmlauthor{Zheng-Jun Zha}{ustc}
  \end{icmlauthorlist}

  \vspace{2pt}
  {\centering\small\textbf{Code:} \url{https://github.com/Shawn-CodeDev/NoiseSpatialBias}\par}

  \icmlaffiliation{ustc}{University of Science and Technology of China}
  \icmlaffiliation{liauto}{LiAuto Inc.}
  \icmlaffiliation{hust}{Huazhong University of Science and Technology}
  \icmlaffiliation{xhri}{Xi'an High-tech Research Institute}

  \icmlcorrespondingauthor{Wei Zhai}{wzhai056@ustc.edu.cn}
  \icmlcorrespondingauthor{Min Li}{proflimin@163.com}

\icmlkeywords{Text-to-Image Diffusion, Spatial Relations, Initial Noise, Counterfactuals}

  \vskip 0.10in
]

\printAffiliationsAndNotice{\textsuperscript{\dag}Corresponding authors.}

\begin{abstract}
Conditional generative models rely on random sampling for diversity and on external conditions to constrain what they generate. However, how randomness affects adherence to explicit semantic constraints is not yet fully understood. We study this question through spatial relations and find that initial noise systematically biases which objects occupy which locations. By decomposing layout changes under opposite spatial instructions, we find that the largest component of the effect of coarse noise perturbations is independent of the requested direction. We estimate each object's sensitivity to noise channels from early denoiser responses and identify a one-dimensional intervention direction that generalizes to unseen object pairs. In SD3.5-Medium, varying only the coefficient along this direction raises success by 13.48 percentage points for one instruction and lowers it by 17.97 percentage points for its reverse. FLUX.1-dev exhibits a smaller shift in the same direction. These results identify a mechanism by which initial noise biases object placement even when the text specifies the opposite arrangement.
\end{abstract}

\section{Introduction}
\label{sec:intro}

\begin{figure*}[!t]
\centering
\includegraphics[width=\textwidth]{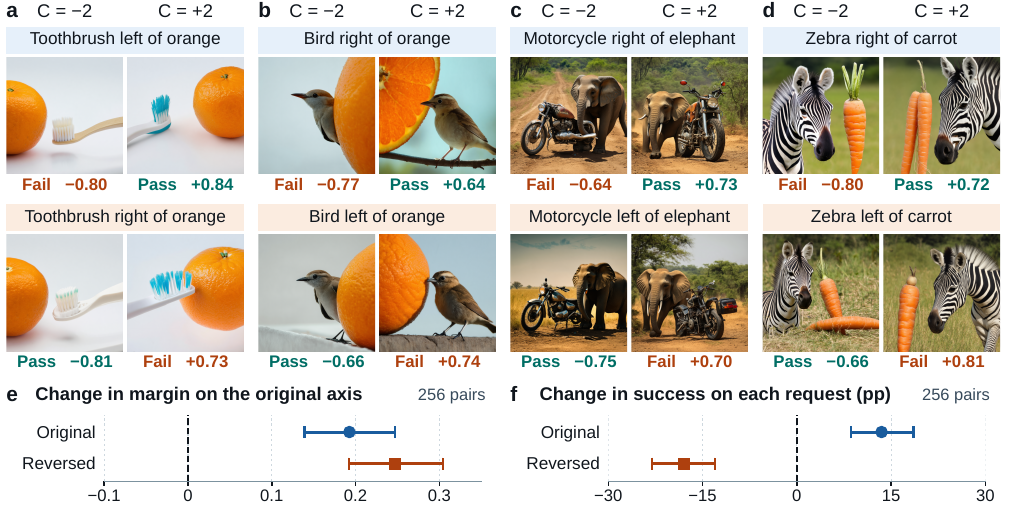}
\caption{\textbf{Noise-induced spatial preferences.} \textbf{(a--d)} Under opposite spatial instructions (blue vs.\ orange), intervening along the same noise direction induces consistent relative displacements but opposite changes in prompt adherence. The four examples shown are all pairs among the 256 tested that meet the strict reversal criterion ($-0.5$ to $+0.5$) under both instructions. \textbf{(e, f)} Margin $G$ and success changes (pp) over all 256 unseen pairs on SD3.5-Medium, averaged across control levels, with 95\% pair bootstrap intervals.}
\label{fig:hero}
\end{figure*}

Diversity and consistency with the conditioning input are two central goals of conditional generation. Diffusion models sample from a high-dimensional noise distribution to produce diverse images under a given condition. Ideally, the resulting variation should remain consistent with that condition. In practice, initial noise can alter both visual attributes left unspecified by the prompt and semantic content that the prompt explicitly constrains. Understanding how randomness affects these constraints is central to explaining and improving control over conditional generation.

Spatial relations bring this tension into focus. Unlike an individual attribute such as object category, a spatial relation depends on how object identities are assigned to locations. Reassigning the objects to the same locations can reverse the meaning of a spatial relation while preserving the object count, the set of occupied positions, and the distances between them. This property makes spatial relations particularly useful for studying how randomness affects structured semantic constraints.

Prior work has identified spatial structure in initial noise that predicts where objects will appear and how they will be distributed across an image \citep{ban2025crystal,dahary2025decisive,gu2026layout}. These findings have informed both seed selection and layout control \citep{guo2024initno,xu2025goodseed}. Yet correlations between noise and final layouts leave open which components of a high-dimensional noise sample influence the placement of specific objects and how their effects interact with the text. Better agreement with a spatial instruction could reflect greater responsiveness to the instruction or a noise-induced preference for a layout that happens to satisfy it. Standard measures of prompt adherence cannot readily distinguish the two.

Our key observation is that these explanations predict different responses when the instruction is reversed. If an intervention improves instruction following, the displacement it induces should reverse with the requested direction. A preference for a particular layout should instead shift each object in the same direction across instructions. In \Cref{fig:hero}, the same noise intervention shifts the objects' relative positions consistently under opposite instructions, improving adherence to one and impairing adherence to the other. This difference lets us separate the effects of noise and text on object placement.

Using this reversal test, we first locate where this preference lives by exchanging coarse spatial components between independent noise samples while varying noun order and the direction word independently. Decomposing the resulting layout changes separates shared displacements from responses following the requested direction or phrasing. Although text conditioning grows during denoising, the shared displacement remains largest, indicating that coarse noise exerts a stable, object-specific influence on placement.

To trace the source of this effect, we estimate each object's sensitivity to local noise channels from the denoiser's first forward pass. Pooling responses across object pairs yields a channel vector for each object. The difference between two such vectors, combined with a spatial direction, defines a one-dimensional subspace of the initial noise. Estimating these vectors requires no supervision from final images. They generalize to unseen combinations of familiar objects, allowing us to test the causal effect of the corresponding placement bias in isolation.

Our main contributions are threefold:
\begin{list}{\textbullet}{\setlength{\leftmargin}{10pt}\setlength{\labelwidth}{6pt}\setlength{\labelsep}{4pt}\setlength{\itemsep}{1.5pt}\setlength{\parsep}{0pt}\setlength{\topsep}{3pt}}
\item \textbf{Reversal-based decomposition.} We introduce an instruction-reversal protocol rendering identical noise under opposite spatial requests along a fixed axis, separating noise-induced spatial preferences from prompt adherence and showing that coarse low-frequency noise drives a dominant shared displacement across wordings.
\item \textbf{Label-free object-specific direction.} From the denoiser's first forward pass alone, without supervision from final images, we estimate per-object channel vectors and combine them with a spatial gradient into a one-dimensional noise subspace that predicts this shared shift on unseen pairs.
\item \textbf{Controlled causal verification.} On 256 unseen pairs, editing this single coefficient systematically shifts relative placement well beyond an energy-matched orthogonal control (\Cref{tab:effect}); the shift replicates at smaller scale on FLUX.1-dev, typically relocates both objects rather than swapping them in place, and weakens under natural-amplitude sign reflection.
\end{list}

\section{Related Work}
\label{sec:related}

\paragraph{Diffusion representations.}
In diffusion and flow-matching models \citep{ho2020denoising,lipman2023flow,esser2024scaling}, cross-attention maps link tokens to image regions \citep{hertz2023p2p,tang2023daam}, enabling readout guidance \citep{luo2024readout}, emergence tracking \citep{tinaz2025emergence}, omission detection \citep{baek2026omission,betti2026head}, and spatial analysis \citep{rastegar2025infsplign,wang2026circuits,yiflach2026steer}. Rather than intervening mid-sampling, we trace an object-specific bias from the first pass to an \emph{input} noise direction and test if it persists through generation.

\paragraph{Initial noise and seed selection.}
Turning to inputs, initial noise shapes layout and count \citep{ban2025crystal,dahary2025decisive,gu2026layout} and prompt adherence \citep{guo2024initno,xu2025goodseed,qi2026noises,chen2026seeds}, motivating early trajectory selection \citep{guo2026probeselect,mcdermott2026liveseed,zhang2026coretoken}. Yet ranking seeds by average relation accuracy \citep{li2025reliable} cannot distinguish instruction responsiveness from a noise-induced spatial preference; our instruction-reversal protocol (\Cref{sec:method}) directly separates the two.

\paragraph{Coarse structure and semantic patches.}
Most closely related, \citet{wang2025seeds} steer composition via patch PCA without distinguishing object identity, while cross-attention patch swapping \citep{mao2023guided,mao2024lottery} transfers all channels jointly. Motivated by these gaps, \Cref{sec:method} fixes the spatial gradient, isolates one object-specific channel direction against an energy-matched control, and reverses direction independently of mention order \citep{zhang2026order} to separate shared biases from adherence.

\section{From Initial Noise to Object Placement}
\label{sec:method}

Building on these gaps, we formalize four pieces: a fixed-axis placement metric (\Cref{sec:geometry}), a first-pass attention readout (\Cref{sec:readout}), object-level channel vectors defining a one-dimensional noise subspace (\Cref{sec:projection}), and an energy-matched orthogonal intervention (\Cref{sec:experiment}). Let $(A,\delta,B)$ request object $A$ in direction $\delta$ from $B$, with unit vector $e_\delta$ defining one shared physical axis across noise, attention maps, and images; holding $A$, $B$, and $e_\delta$ fixed, $r=+1$ marks the original prompt and $r=-1$ its reverse.

\subsection{Measuring Order and Separation}
\label{sec:geometry}

To score whether $A$ appears cleanly on the requested side of $B$, let $d$ be $A$'s detected center minus $B$'s, and let $s$ be the sum of their box widths (horizontal) or heights (vertical). Projecting $d$ onto $e_\delta$ gives
\begin{equation}
  x=e_\delta^\top d,
  \label{eq:x}
\end{equation}
which flips sign when $A$ and $B$ trade places while leaving their Euclidean separation $\|d\|_2$ unchanged.

Because $x>0$ still allows heavy overlap or perpendicular offset, we follow GenEval \citep{ghosh2023geneval} and define the size-adjusted margin $G$ and binary success $Y_r$ as
\begin{equation}
  G=\frac{\operatorname{sign}(x)\,[|x|-0.1s]_+}{\|d\|_2},
   \quad Y_r=\mathbb I[rG>0.5],
  \label{eq:geometry}
\end{equation}
where $[a]_+=\max(a,0)$. Subtracting $0.1s$ enforces minimum size-adjusted separation, and dividing by $\|d\|_2$ measures alignment along $e_\delta$ (so $rG>0.5$ ensures clear separation and small angular error). Using the highest-confidence detection per class, we set $G=0$ if a detection is missing or centers coincide. Anchoring $G$ to the original axis means raising $G$ lifts $Y_{+1}$ and lowers $Y_{-1}$; $Y$ denotes success on the evaluated prompt.

\subsection{A Spatial Contrast Inside the Denoiser}
\label{sec:readout}

Final margins show \emph{what} emerged, not \emph{how} noise initiates it. To observe spatial preferences as they form, we read the denoiser's first forward pass: given image query $Q_{h,q}$ at site $q$ in head $h$, text keys $K_{h,t}$, and noun token span $T$, we compute
\begin{equation}
 \ell_h(q,T)=\log\!\left[
 \frac{1}{|T|}\sum_{t\in T}
 \exp\!\left(\frac{Q_{h,q}^{\top}K_{h,t}}{\sqrt{d_h}}\right)\right],
 \label{eq:lme}
\end{equation}
with head dimension $d_h$. Averaging over $T$ handles multi-token nouns, and differencing $T_A$ and $T_B$ cancels the shared softmax normalizer. Averaging over $H$ heads gives
\begin{equation}
 b(q)=\frac{1}{H}\sum_h \big[\ell_h(q,T_A)-\ell_h(q,T_B)\big],
 \label{eq:b}
\end{equation}
which is positive at sites favoring $A$ and negative at sites favoring $B$.

To test whether this preference tilts along the requested axis $e_\delta$, let $u_\delta(q)$ be a centered spatial coordinate increasing along $e_\delta$ with unit mean absolute value, and define the spatial score as
\begin{equation}
 S_{\rm pos}=2\Cov_q(u_\delta,b).
 \label{eq:score}
\end{equation}
Centering removes uniform $A$-over-$B$ preference, so $S_{\rm pos}$ grows when attention to $A$ slopes upward along $e_\delta$. We write $S_j$ at denoiser call $j$ in a chosen block; multiplying a prompt-frame score by $r$ maps it to the original axis.

\subsection{Estimating an Input Direction from Nouns}
\label{sec:projection}

\paragraph{Local response.}
To find which noise channels drive $b(q)$, we align four samples per fitting prompt $c$ with first-call maps on $8\times8$ grids, summing noise per channel divided by $\sqrt{\text{area}}$ (preserving unit variance) and averaging $b(q)$. Removing each cell's across-sample mean and each sample's spatial mean yields centered $\tilde z_{ik}$ and $\tilde b_{ik}$ in sample $i$, cell $k$; we fit
\begin{equation}
 w_c=\arg\min_w\sum_{i,k}
      (\tilde b_{ik}-w^\top \tilde z_{ik})^2,
 \label{eq:slope}
\end{equation}
which captures which latent channels locally push first-call attention toward $A$ over $B$ for prompt $c$.

\paragraph{Sharing evidence across pairs.}
A prompt-specific $w_c$ cannot generalize to new pairs. Because $b(q)$ contrasts $A$ against $B$ and objects alternate roles across prompts, we decompose $w_c$ into a shared intercept $w_0$ and an object-specific channel vector $v_a$ per noun:
\begin{equation}
 \sum_{c=(A,\delta,B)}\!\!
 \|w_c-w_0-v_A+v_B\|_2^2+\sum_a\|v_a\|_2^2,
 \label{eq:nouns}
\end{equation}
where the quadratic penalty fixes the scale and regularizes rare nouns. Because this fit uses only the first denoiser step without image labels, $v_A-v_B$ immediately predicts channel sensitivity for any unseen pair of familiar nouns.

\paragraph{A signed coefficient.}
Let $a_\delta$ be the centered coarse-grid ramp along $e_\delta$, repeated within each cell with unit Euclidean norm. Multiplying $a_\delta$ by the unit channel difference defines a unit direction $P$ spanning a one-dimensional noise subspace, and its scalar projection:
\begin{equation}
 \begin{aligned}
 &P(q)=a_\delta(q)\frac{v_A-v_B}{\|v_A-v_B\|_2},\\[2pt]
 &C(z,A,\delta,B)=\langle z,P\rangle,
 \end{aligned}
 \label{eq:input}
\end{equation}
summed over sites and channels. Raising $C$ reinforces $v_A-v_B$ on $A$'s original side. Swapping nouns negates $v_A-v_B$ and reversing direction negates $a_\delta$, so equivalent prompts share identical $P$ and $C$; we build $P$ once from the original prompt and hold it fixed when reversing direction.

\begin{figure}[!t]
\centering
\includegraphics[width=\columnwidth]{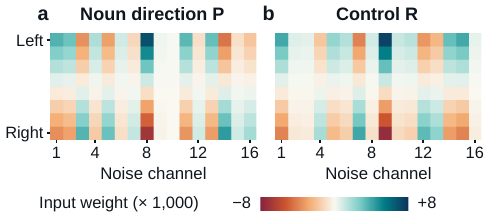}
\caption{\textbf{Same spatial gradient, different channels.} Each column shows one channel's left-to-right weights for the toothbrush and orange in \Cref{fig:hero}(a). The noun direction $P$ and orthogonal control $R$ carry equal energy at every site.}
\label{fig:channels}
\end{figure}

\subsection{Changing a Single Component of Initial Noise}
\label{sec:experiment}

Any coarse spatial gradient might disturb layout regardless of channels. To isolate the object-specific direction, we construct an energy-matched orthogonal control $R$ per pair by sampling a Gaussian channel vector, projecting out $v_A-v_B$, normalizing, and scaling by $a_\delta$ (\Cref{fig:channels}), so $P$ and $R$ share identical spatial shape and energy everywhere.

Projecting out $P$ and $R$ from $z$ leaves an orthogonal residual $z_\perp$. Since a Gaussian projection onto a unit tensor has unit variance, setting the $P$ and $R$ coordinates independently to $\pm 2$ applies a two-standard-deviation shift with equal input norms:
\begin{equation}
 z_{st}=z_\perp+2sP+2tR,\qquad s,t\in\{-1,+1\}.
 \label{eq:factorial}
\end{equation}
Writing $F_{st}=F(z_{st})$ for any measured outcome $F$, this $2\times 2$ factorial design isolates the main effect of each direction by averaging over the two levels of the other:
\begin{equation}
 \begin{aligned}
 \Delta_P F&=\tfrac12\sum_t(F_{+t}-F_{-t}),\\
 \Delta_R F&=\tfrac12\sum_s(F_{s+}-F_{s-}).
 \end{aligned}
 \label{eq:effects}
\end{equation}
Subtracting the control yields the diagonal contrast
\begin{equation}
 (\Delta_P-\Delta_R) F=F_{+-}-F_{-+},
 \label{eq:diagonal}
\end{equation}
which flips both signs, while $F_{++}$ and $F_{--}$ separate $P$ and $R$ individually.

\section{Experiments}
\label{sec:experiments}

We proceed in five steps: locating the influential noise frequencies (\Cref{sec:coarse}), reversing instructions to separate shared displacements from instruction-dependent responses (\Cref{sec:cross}), testing whether $C$ predicts that shared displacement (\Cref{sec:following}), intervening causally on unseen pairs and a second generator (\Cref{sec:direction}), and testing natural-amplitude reflection (\Cref{sec:reflect}).

\paragraph{Generators and prompts.}
Our primary study uses SD3.5-Medium \citep{stabilityai2024sd35}, and we replicate the intervention on FLUX.1-dev \citep{bfl2024flux}. Both run 28 Euler steps at $1024^2$ resolution with 16 latent channels on a $128^2$ grid, reading conditional attention at blocks 8 and 12, respectively. Prompts span 80 object classes balanced over four cardinal directions.

\paragraph{Splits and inference.}
To prevent leakage, we use three disjoint pair splits: 192 fitting pairs (four samples each; first 128 for wording and schedule checks), 64 held-out pairs for exchange and prediction analyses, and 256 unseen noun combinations (template changed from \emph{a photo of} to \emph{a photograph showing}) for causal intervention. Pairs carry equal weight; 95\% confidence intervals (CIs) bootstrap pairs 10,000 times with samples, wordings, and edits grouped, and two-sided tests use Holm correction per family.

\subsection{Locating the Influential Noise Component}
\label{sec:coarse}

\begin{figure*}[!t]
\centering
\includegraphics[width=\textwidth]{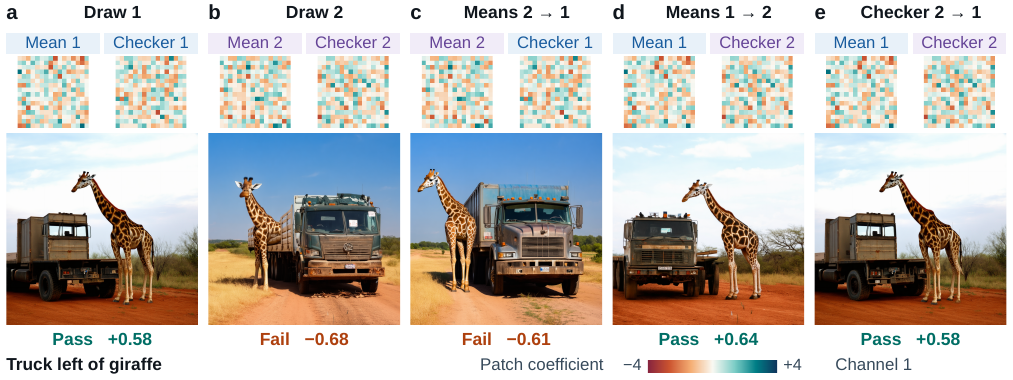}
\caption{\textbf{Which part of an initial noise sample carries object order?} All panels request a truck left of a giraffe. \textbf{(a, b)} Two initial noise samples. \textbf{(c, d)} Reciprocal patch-mean exchanges reverse the order in both directions. \textbf{(e)} Transferring the checkerboard component preserves the original success. Grids show mean and checkerboard coefficients of $8\times8$ patches in one channel, with numbers identifying the source sample. Of 64 pairs, this is the unique pair where both mean exchanges cross both margin thresholds while the checkerboard exchange preserves success.}
\label{fig:means}
\end{figure*}

Testing 128 prompts under two perturbations, swapping both noun order and direction word (preserving the relation) or halving sampling to 14 steps, shows that the ordered offset from $B$ to $A$ aligns far more closely for matching than different seeds (\Cref{tab:match}), confirming persistent spatial structure.

\begin{table}[!t]
\smalltable
\caption{\textbf{Relative position persists across changes in wording and schedule.} Mean cosine between ordered center offsets. Of 128 prompts, $n$ yield distinct detected centers for at least two seeds under both conditions.}
\label{tab:match}
\begin{tabular*}{\columnwidth}{@{\extracolsep{\fill}}lrrrr@{}}
\toprule
Change & $n$ & Same & Other & Gap [95\% CI]\\
\midrule
Wording & $83$ & $\mathbf{.433}$ & $.223$ & $\pos{.209}\ [ .143,.279]$\\
28 to 14 steps & $89$ & $\mathbf{.824}$ & $.337$ & $\pos{.487}\ [ .388,.591]$\\
\bottomrule
\end{tabular*}
\end{table}

\paragraph{Patch-mean versus checkerboard exchanges.}
Where in the noise tensor does this preference live? Pairing the first two samples $z,z'$ per held-out prompt, we define orthogonal projectors $L$ (local spatial average, or patch mean) and $H$ (checkerboard mode) within each $8\times8$ patch per channel and splice one component from $z'$ into $z$:
\begin{equation}
 z_D=z+D(z'-z),\qquad D\in\{L,H\}.
 \label{eq:exchange}
\end{equation}
Both replace one coefficient per patch with equal Gaussian energy, yet patch means survive spatial averaging while checkerboard modes cancel locally. At nearly identical input distances (90.58 vs.\ 90.51), exchanging patch means drives much larger shifts across the denoiser (\Cref{fig:response}(a, b)), changing margin $G$ by $.327$ vs.\ $.042$ and flipping 23.44\% of outcomes compared to 0.00\% for checkerboard swaps (\Cref{tab:coarse}).

\begin{table}[!t]
\smalltable
\caption{\textbf{Effect of exchanging patch means or checkerboard coefficients.} Mean absolute change over 64 held-out pairs. A flip is a gain or loss of success; intervals compare the two exchanges within pairs.}
\label{tab:coarse}
\begin{tabular*}{\columnwidth}{@{\extracolsep{\fill}}lrrr@{}}
\toprule
Measure & Means & Checker & Difference [95\% CI]\\
\midrule
Input $\ell_2$ distance & $90.58$ & $90.51$ & --\\
Score $S_1$ & $\mathbf{.434}$ & $.010$ & $\pos{.424}\ [.310,.562]$\\
Score $S_7$ & $\mathbf{1.345}$ & $.037$ & $\pos{1.309}\ [1.015,1.639]$\\
Margin $G$ & $\mathbf{.327}$ & $.042$ & $\pos{.285}\ [.203,.371]$\\
Flips (\%) & $\mathbf{23.44}$ & $0.00$ & $\pos{23.44}\ [14.06,34.38]$\\
\bottomrule
\end{tabular*}
\end{table}

\paragraph{Reciprocal swaps.}
To verify inheritance rather than disruption, we swap patch means reciprocally (\Cref{fig:means}). Let $F_{ik}$ denote the outcome using sample $i$'s patch means and sample $k$'s residual, with main effects $a$ (means) and $b$ (residual). Following the mean donor implies $a^2>b^2$, captured by
\begin{equation}
 a^2-b^2=(F_{22}-F_{11})(F_{21}-F_{12}).
 \label{eq:donor}
\end{equation}
Decomposing the four-condition variance confirms that patch means explain 80.8\% of the variance in $S_7$ and 71.7\% in $G$, outweighing all remaining within-patch components combined (\Cref{tab:donor}). Yet under a single prompt, a fixed assignment bias still looks identical to better instruction following.

\begin{table}[!t]
\smalltable
\caption{\textbf{Variance attributed to patch means versus residuals.} Shares of the four-condition sum of squares (\%) over 64 pairs. We test the mean of \Cref{eq:donor} against zero with Holm correction over 12 contrasts.}
\label{tab:donor}
\begin{tabular*}{\columnwidth}{@{\extracolsep{\fill}}lrrrr@{}}
\toprule
Response & Means & Residual & Interaction & $p$\\
\midrule
$S_7$ & $\pos{80.8}$ & $9.1$ & $10.0$ & $\mathbf{.0014}$\\
Margin $G$ & $\pos{71.7}$ & $14.3$ & $14.1$ & $\mathbf{.0014}$\\
\bottomrule
\end{tabular*}
\end{table}

\subsection{Reversing the Spatial Request}
\label{sec:cross}

\begin{figure*}[!t]
\centering
\includegraphics[width=\textwidth]{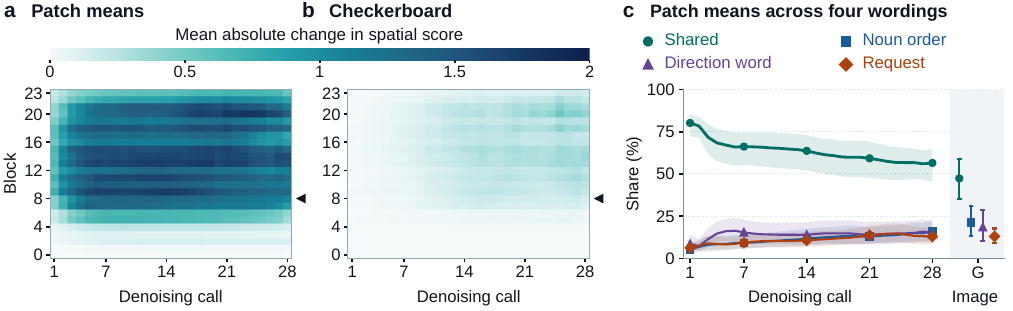}
\caption{\textbf{Patch means drive a stronger spatial effect across the denoiser.} \textbf{(a, b)} Mean absolute change in score over 64 pairs under the original wording, on a common linear scale. \textbf{(c)} Share of squared change across four wordings attributed to each term of \Cref{eq:four} at block 8 (triangles in (a, b)) and in margin $G$ (right). Bands and bars show 95\% pair bootstrap intervals.}
\label{fig:response}
\end{figure*}

To separate noise-induced spatial preferences from instruction-dependent adherence, we render original, mean-exchanged, and checkerboard inputs across all four wordings formed by flipping noun mention order ($N\in\{+1,-1\}$) and direction word ($D\in\{+1,-1\}$) independently \citep{zhang2026order}. Flipping both preserves the requested physical relation ($r=ND=+1$), whereas flipping only one reverses it ($r=-1$). Measuring the exchange shift $f(N,D)$ in $G$ or $S_j$ in the fixed frame gives an exact orthogonal decomposition:
\begin{equation}
 f(N,D)=\beta_0+N\beta_N+D\beta_D+ND\beta_{ND}.
 \label{eq:four}
\end{equation}
Here $\beta_0$ averages across all four wordings to capture movement toward the same physical side regardless of phrasing, $\beta_{ND}=\tfrac14\sum_{N,D}ND\,f(N,D)$ captures movement that flips to follow the requested side, and $\beta_N,\beta_D$ capture pure phrasing effects.

Summing squared terms across pairs shows that $\beta_0$ dominates (\Cref{fig:response}(c)): it explains $80.2\%$ of call-1 shifts and $47.4\%$ of final margin $G$ variance (versus $13.0\%$ for $\beta_{ND}$, Holm $p=.0063$; $56.5\%$ on raw pixel offsets), whereas prompt-aligned averaging cancels $\beta_0$ identically. Phrasing still modulates this shared bias: comparing equivalent wordings ($ND=+1$) isolates $2(\beta_N+\beta_D)$ and yields large margin ($.447$ vs.\ $.054$) and success gaps (\Cref{tab:equiv}). Even without editing, reversing the direction word at fixed noise preserves the original order in 51 of 80 mutually detected cases (\Cref{app:wording}).

\begin{table}[!t]
\smalltable
\caption{\textbf{Equivalent requests can respond differently.} Mean absolute gap between exchange effects for original and inverse wordings ($ND=+1$) across 64 pairs; the last column compares exchanges.}
\label{tab:equiv}
\begin{tabular*}{\columnwidth}{@{\extracolsep{\fill}}lrrr@{}}
\toprule
Outcome & Means & Checker & Difference [95\% CI]\\
\midrule
$S_7$ & $\mathbf{1.333}$ & $.061$ & $\pos{1.273}\ [.997,1.567]$\\
Margin $G$ & $\mathbf{.447}$ & $.054$ & $\pos{.393}\ [.286,.505]$\\
Success (pp) & $\mathbf{34.38}$ & $0.00$ & $\pos{34.38}\ [23.44,46.88]$\\
\bottomrule
\end{tabular*}
\end{table}

\begin{table}[!t]
\smalltable
\caption{\textbf{Predictive power of the input projection $C$.} Within-prompt correlations across four unmodified noise samples for 64 held-out pairs, with two-sided $p$ values against 10,000 within-direction noun permutations or random orthogonal vectors.}
\label{tab:corr}
\begin{tabular*}{\columnwidth}{@{\extracolsep{\fill}}lrrr@{}}
\toprule
Outcome & $r$ [95\% CI] & $p_{\rm perm}$ & $p_{\rm orth}$\\
\midrule
$S_1$ & $\pos{.393}\ [ .265,.518]$ & $\mathbf{<.001}$ & $\mathbf{<.001}$\\
$S_7$ & $\pos{.301}\ [ .159,.441]$ & $\mathbf{<.001}$ & $\mathbf{<.001}$\\
$S_{28}$ & $\pos{.283}\ [ .134,.415]$ & $\mathbf{<.001}$ & $\mathbf{<.001}$\\
$G$ & $\mathbf{.151}\ [-.007,.304]$ & $\mathbf{.031}$ & $\mathbf{.039}$\\
$Y$ & $.098\ [-.064,.252]$ & $.157$ & $.178$\\
\bottomrule
\end{tabular*}
\end{table}

\subsection{Predicting the Shared Response from Noise}
\label{sec:following}

\begin{figure*}[!t]
\centering
\includegraphics[width=\textwidth]{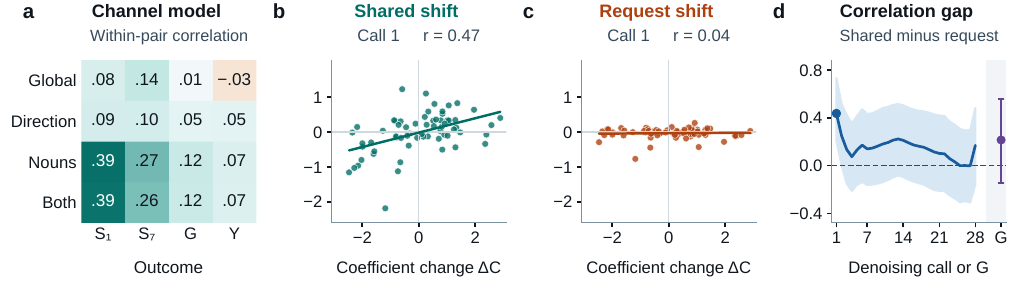}
\caption{\textbf{Predicting the shared exchange response from initial noise.} \textbf{(a)} Within-prompt correlations for channel models with an intercept alone or with direction, noun, or both terms. \textbf{(b, c)} Across 64 held-out pairs, $\Delta C$ tracks the shared component ($\beta_0$) of call-1 shifts far better than the request component ($\beta_{ND}$). \textbf{(d)} Paired correlation gap over denoiser calls and in margin $G$, with pointwise 95\% bootstrap intervals.}
\label{fig:bridge}
\end{figure*}

\paragraph{Prediction across unedited samples.}
Patch-mean exchanges alter 4,096 coefficients jointly; we now test whether the single learned projection $C$ (\Cref{sec:projection}) predicts this shared signal on the 64 held-out pairs. Across four unmodified samples per pair (centered within prompts to remove pair difficulty), $C$ correlates highest at call 1 ($r=.393$, \Cref{tab:corr}) and weakens toward final success as later steps add noise variation. Permuting noun vectors within direction or substituting random orthogonal vectors sharply reduces the correlation, and intercept-only or direction-only fits miss most of it (\Cref{fig:bridge}(a)), confirming that noun-specific channel weights carry the signal.

\paragraph{Prediction across wordings.}
Because $a_\delta$ is constant on each $8\times8$ patch, patch-mean swaps transfer $C$ directly (up to rounding) whereas checkerboard swaps leave $C$ unchanged, giving one predicted shift $\Delta C=C(z')-C(z)$ across all four wordings. At call 1, $\Delta C$ tracks $\beta_0$ far better than $\beta_{ND}$ (\Cref{fig:bridge}(b, c)), though the final-image gap narrows and spans zero (\Cref{fig:bridge}(d)) because swapping all 4,096 patch means lets 4,095 other coordinates add noise over 28 steps. Proving causality therefore requires holding the residual fixed and editing $C$ alone.

\subsection{Causal Intervention on Object Assignment}
\label{sec:direction}

\begin{figure*}[!t]
\centering
\includegraphics[width=\textwidth]{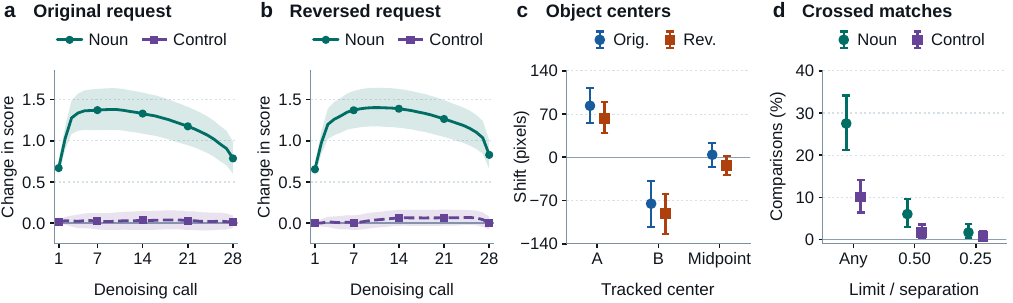}
\caption{\textbf{Causal effect of the noun coefficient on scores and object centers.} \textbf{(a, b)} Fixed-dose effects on $S_j$ on the original axis over 256 unseen pairs. \textbf{(c)} Mean displacements along that axis for each center and their midpoint across 123 pairs detected in all eight images. \textbf{(d)} Among 149 pairs detected under the original request, fraction with a closer crossed match under tighter root mean square (RMS) distance bounds relative to mean separation. Bands and bars show 95\% pair bootstraps.}
\label{fig:intervention}
\end{figure*}

\begin{table*}[!t]
\smalltable
\caption{\textbf{Single-coefficient intervention under opposite instructions.} Mean effects over 256 unseen pairs with 95\% intervals. Margin $G$ uses the original axis, while success (pp) follows each prompt. Rescoring evaluates the original images at $G<-0.5$ and $|G|>0.5$; reversed rows render identical inputs under the opposite direction word. Signed reflections compare positive and negative endpoints at natural amplitudes. Holm families group four original, two reversed, and six reflection tests; dashes mark descriptive contrasts.}
\label{tab:effect}
\begin{tabular*}{\textwidth}{@{\extracolsep{\fill}}llrrrcc@{}}
\toprule
Comparison & Measure & Noun $\Delta_P$ & Control $\Delta_R$ & $\Delta_P-\Delta_R$ & $p_P$ & $p_{P-R}$\\
\midrule
Original request & Margin $G$ & $\pos{.193}\ [.139,.247]$ & $.020\ [-.012,.052]$ & $\pos{.173}\ [.113,.234]$ & $\mathbf{<.001}$ & $\mathbf{<.001}$\\
Reversed request & Margin $G$ & $\pos{.247}\ [.192,.304]$ & $.013\ [-.019,.044]$ & $\pos{.234}\ [.170,.301]$ & $\mathbf{<.001}$ & $\mathbf{<.001}$\\
\addlinespace[2pt]
Original request & Success & $\pos{13.48}\ [8.59,18.55]$ & $0.98\ [-2.54,4.69]$ & $\pos{12.50}\ [6.25,18.75]$ & $\mathbf{<.001}$ & $\mathbf{<.001}$\\
Reversed request & Success & $\negv{-17.97}\ [-23.05,-13.09]$ & $-2.34\ [-5.66,.98]$ & $\negv{-15.63}\ [-21.48,-9.77]$ & -- & --\\
\midrule
Rescore original & $G<-0.5$ (pp) & $\negv{-9.77}\ [-13.87,-5.66]$ & $-0.78\ [-3.12,1.56]$ & $\negv{-8.98}\ [-13.28,-4.69]$ & -- & --\\
& $|G|>0.5$ (pp) & $3.71\ [-1.76,9.38]$ & $0.20\ [-3.71,4.30]$ & $3.52\ [-3.12,10.55]$ & -- & --\\
\midrule
Signed reflection & Margin $G$ & $\mathbf{.058}\ [.014,.103]$ & $-.018\ [-.056,.018]$ & $\pos{.076}\ [.023,.129]$ & $.059$ & $\mathbf{.041}$\\
& Success & $4.69\ [0.00,9.38]$ & $0.39\ [-3.91,4.69]$ & $4.30\ [-1.56,10.16]$ & $.136$ & $.305$\\
\bottomrule
\end{tabular*}
\end{table*}

After locking the edit scale and test families on 64 held-out pilot pairs, we apply the $2\times 2$ edit (\Cref{eq:factorial}) to 256 unseen pairs. From call 1 onward, the spatial score responds far more strongly to $P$ than to $R$ under either prompt (\Cref{fig:intervention}(a, b)). Unlike natural-sample correlations, which decay across steps, this fixed-dose gap initially widens because unedited variation grows faster when the residual is not held fixed.

\paragraph{Reversing the instruction at identical inputs.}
Rendering the same four inputs under the opposite direction word while keeping nouns, spatial gradient, and edit signs fixed separates assignment bias from compliance. Raising $C$ shifts margin $G$ toward the original order under both original ($\Delta_P=.193$, $\Delta_P-\Delta_R=.173$, $p<.001$) and reversed prompts ($\Delta_P=.247$, $\Delta_P-\Delta_R=.234$, $p<.001$). Success rises by 13.48 percentage points (pp) on one prompt and falls by 17.97 pp on its reverse (\Cref{tab:effect}), confirming that one noise coordinate biases placement even against the text.

\paragraph{Per-object displacement.}
Pair-level signs agree whenever both responses are nonzero, ruling out disjoint subsets. Across 123 pairs detected in all eight images, $A$ moves forward and $B$ moves backward along the original axis under both prompts while their midpoint barely moves (\Cref{fig:intervention}(c)), ruling out rigid translation.

\begin{figure*}[!t]
\centering
\includegraphics[width=\textwidth]{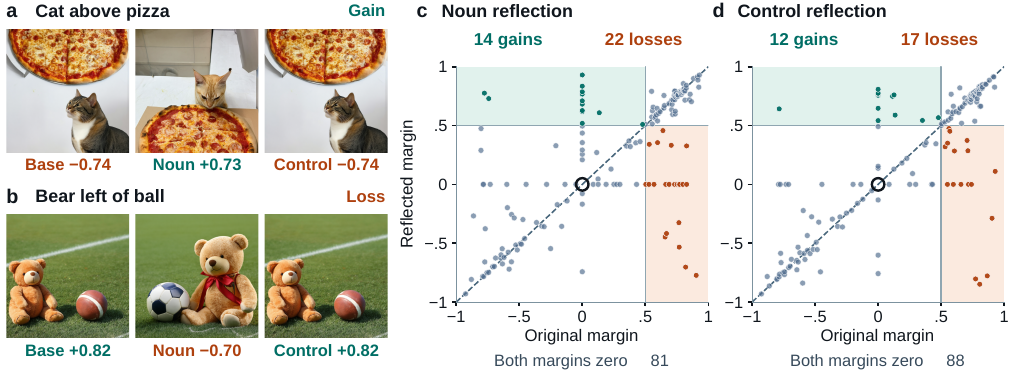}
\caption{\textbf{At sampled amplitudes, reflection can repair or spoil an assignment.} \textbf{(a, b)} First repaired reversal and first inverted success in the fixed list, labeled by margin $G$. \textbf{(c, d)} Original versus reflected margins across 256 samples; open circles mark zero-margin pairs (including omissions), the diagonal marks no change, and teal/orange regions mark gains/losses at $G=0.5$.}
\label{fig:natural}
\end{figure*}

\paragraph{Order reversals versus in-place swaps.}
Do $A$ and $B$ literally trade boxes when passing each other? In \Cref{eq:diagonal}, some gains flip images satisfying the opposite prompt, but most pass through missing detections or sub-threshold layouts. Direct reversals show shorter crossed-identity than same-name center distances, yet tightening proximity bounds steadily shrinks the $P$--$R$ gap (\Cref{fig:intervention}(d)), proving that reversals usually relocate both objects rather than swapping them in place.

\paragraph{Fresh samples and a second generator.}
Repeating the edit on two fresh samples across 32 pairs (refitting noun vectors per model) reproduces the shift on SD3.5-Medium. On FLUX.1-dev, both sets shift in the same direction at a smaller scale (bootstrap excludes zero, adjusted paired test inconclusive), with little success change since modest shifts rarely cross $0.5$.

\subsection{Intervention at Naturally Sampled Amplitudes}
\label{sec:reflect}

Setting $C=\pm 2$ isolates causality cleanly yet exceeds one typical Gaussian coordinate. To stay within the natural prior, we reflect each sample across the hyperplane orthogonal to $V\in\{P,R\}$:
\begin{equation}
 z^{(V)}=z-2\langle z,V\rangle V,
 \label{eq:reflection}
\end{equation}
which flips only the sign of $\langle z,V\rangle$, moving the input by $2|\langle z,V\rangle|$ while preserving isotropic Gaussianity.

\paragraph{Signed contrast versus unconditional reflection.}
Multiplying $F(z)-F(z^{(V)})$ by $\operatorname{sign}(\langle z,V\rangle)$ places the positively oriented endpoint first so repairs and losses count consistently (\Cref{fig:natural}). At sampled amplitudes, $P$ still exceeds $R$ in signed margin ($\Delta_P-\Delta_R=.076$, $p=.041$, \Cref{tab:effect}), whereas the success interval spans zero.

\begin{table}[!b]
\smalltable
\caption{\textbf{Conditional reflection as a steering policy.} Changes from 89 original successes across 256 samples. Reflecting only the 133 with $C<0$ changes success by $+0.78$ pp $[-2.34,3.91]$ (exact two-sided McNemar $p=.804$).}
\label{tab:recover}
\begin{tabular*}{\columnwidth}{@{\extracolsep{\fill}}lrrr@{}}
\toprule
Reflection rule & Gains & Losses & Successes\\
\midrule
Control, all samples & $12$ & $17$ & $84$\\
Noun, all samples & $14$ & $22$ & $81$\\
Noun, only $C<0$ & $9$ & $7$ & $\mathbf{91}$\\
\bottomrule
\end{tabular*}
\end{table}

\paragraph{Conditional reflection.}
Reflecting only the 133 samples with $C<0$ moves every edit toward the positive side before rounding, yet yields just 9 gains against 7 losses (\Cref{tab:recover}). Because \Cref{eq:reflection} scales step size by $|\langle z,P\rangle|$, the mean reflection distance along $P$ is only $1.84$ (versus $4.0$ at $C=\pm 2$), taking tiny steps near $C=0$ even when correcting the layout requires large shifts. Across the 181 pairs with persistent detections, signed margin still shifts by $+.090$ along $P$ versus $-.025$ along $R$ ($77.95$ extra pixels), yet these modest shifts rarely cross the $0.5$ threshold or recover omissions. A causal noise direction thus does not yield an effective single-step steering rule at natural amplitudes.

\section{Conclusion and Discussion}
\label{sec:conclusion}

Across our experiments, reversing the instruction at fixed noise and axis shows that coarse perturbations induce a dominant instruction-independent displacement, traced to an object-specific one-dimensional noise subspace learned from step one without labels. Two lessons follow.

\paragraph{Implications for seed selection and control.}
First, ranking seeds by adherence can reward noise-induced spatial preferences over genuine responsiveness; pairing seed selection with our reversal test separates the two. Second, because fixed-dose edits relocate objects and natural reflection takes tiny steps near $|C|=0$, reliable steering requires direct magnitude control or later-step guidance.

\paragraph{Implications for spatial evaluation.}
Decomposing binary success exposes another blind spot: across 1,024 primary SD3.5-Medium images, omissions (292) nearly equal order reversals (303), with 195 angle and size shortfalls. Reporting these categories with signed displacement avoids conflating omissions or boundary crossings with swaps.

\paragraph{Limitations and outlook.}
Four boundaries remain. Missed detections leave position unobserved; FLUX.1-dev shows a smaller, inconclusive shift; natural reflection yields near-balanced gains and losses; and extending beyond two-object cardinal relations remains open.

\clearpage
\setlength{\textfloatsep}{3.5pt plus 1pt minus 1pt}
\renewcommand{\arraystretch}{1}
\setlength{\belowcaptionskip}{0pt}
\setlength{\abovecaptionskip}{2pt}
\section*{AI Use Statement}
We used language model assistants for experimental design, implementation, analysis of paired inputs, figure preparation, and manuscript revision. The authors remain fully responsible for verifying all experimental results and claims reported in this paper.

\section*{Impact Statement}
Better understanding of spatial biases in initial noise could help diagnose and control multi-object compositions without manual editing. At the same time, repeatedly steering toward favored arrangements risks narrowing visual diversity, and detector errors can obscure changes in relative position; reporting omissions, order reversals, and ambiguous separations separately helps make such failure modes transparent.

\bibliography{references}
\bibliographystyle{icml2027}

\newpage
\appendix
\onecolumn

\setlength{\intextsep}{5pt plus 1pt minus 1pt}

\section*{\Large Appendix}
\vspace{-4pt}

\section{Experimental Design and Input Checks}
\label{app:design}

\paragraph{Prompts and sampling.}
Our primary SD3.5-Medium panel consists of four noise samples for each of 256 object pairs, with block 8 selected on the original GenEval position prompts before constructing this panel. These 256 pairs split into 192 fitting pairs and 64 exchange pairs, while the 256 combinations for the fixed intervention form a disjoint set. To build these sets, we enumerate directed triples over 80 object classes, identify inverse descriptions of each relation, filter out triples in the 50,000 training and 2,212 test records of GenEval, and exclude unordered pairs used in earlier spatial evaluations. Prompts are ordered by a fixed hash and balanced evenly across the four spatial directions. Each sample runs with classifier-free guidance of 4.5 and an empty negative prompt; noun spans use T5 token offsets shifted by 77 to account for preceding tokens, and readouts use the conditional pass at zero-indexed block 8 (24 heads and 4,096 image queries).

\paragraph{Image measurements.}
For every noun class, we take the highest-confidence detection above 0.3 \citep{cheng2022masked}. Across the 1,024 natural images in our primary panel, 292 miss at least one object, 303 invert the requested order, eight tie along the requested axis, 78 fail the angle criterion, 117 fall short after size adjustment, and 226 succeed.

\paragraph{Paired seed alignment.}
On the first 128 prompts, we compare the original wording against its semantically equivalent inverse and, separately, the 28-step schedule against a 14-step schedule in a shared identity order. For each prompt, let $I$ denote the seeds yielding distinct detected centers under both renderings, with $u_i$ and $v_i$ their unit offset vectors. The excess alignment for shared seeds is
\begin{equation}
 \frac{1}{|I|}\sum_{i\in I}u_i^\top v_i
 -\frac{1}{|I|(|I|-1)}\sum_{i\ne k\in I}u_i^\top v_k,
\end{equation}
which weights every unit vector equally across both terms; requiring $|I|\geq 2$ enables cross-seed pairing without changing the evaluated image set. Replacing each cosine $r$ with $2r^2-1$ tests alignment of the unoriented compositional axis, and both comparisons retain stronger alignment for shared seeds even after discarding offset signs.

\paragraph{Noise exchange.}
For each of the 64 held-out prompts outside noun fitting, we select the first two samples before inspecting outcomes. Each $8\times8$ patch contains 64 entries per channel, so replacing one degree of freedom per patch modifies $16\times16\times16=4{,}096$ coefficients using normalized within-patch basis functions $1/8$ (mean) and $(-1)^{i+j}/8$ (checkerboard). Equal expected input distances follow directly from $\mathbb E\|D(z'-z)\|^2=2\,\mathrm{tr}(D)$ for either orthogonal projector. After rounding to native precision, reassembling the original components reproduces scores and pixels across eight verification samples. \Cref{tab:bothforms} separates gains from losses under two equivalent wordings.

\begin{table}[h]
\smalltable
\caption{\textbf{Outcome shifts under equivalent descriptions.} Each row compares 64 exchanged images against their original samples under two wordings describing the same physical relation, with gains and losses counted on binary success.}
\label{tab:bothforms}
\begin{tabular*}{\textwidth}{@{\extracolsep{\fill}}llrrrr@{}}
\toprule
Wording & Replaced component & Gains & Losses & Flips & Unchanged\\
\midrule
Original & Patch means & $10$ & $5$ & $15$ & $49$\\
Original & Checkerboard & $0$ & $0$ & $0$ & $64$\\
Inverse & Patch means & $6$ & $5$ & $11$ & $53$\\
Inverse & Checkerboard & $0$ & $0$ & $0$ & $64$\\
\bottomrule
\end{tabular*}
\end{table}

\paragraph{Reciprocal swaps.}
Let $\mu$ denote the mean of $F_{11},F_{12},F_{21},F_{22}$ for a given prompt. The main contrasts in \Cref{eq:donor} and their interaction are
\begin{equation}
 a=\frac{F_{21}+F_{22}-F_{11}-F_{12}}{2},\qquad
 b=\frac{F_{12}+F_{22}-F_{11}-F_{21}}{2},\qquad
 h=\frac{F_{11}+F_{22}-F_{12}-F_{21}}{2},
\end{equation}
whose squares sum exactly to $\sum_{ik}(F_{ik}-\mu)^2$. Summing each squared term over the 64 pairs and normalizing by the total weights every component by the variance it induces. Here the residual comprises the entire orthogonal complement of the patch means, including the checkerboard mode and all other zero-mean within-patch patterns.

\paragraph{Continuous displacement.}
Across the 32 pairs where both target classes are detected in the original sample, the mean exchange, and the checkerboard exchange, exchanging patch means produces an extra absolute displacement of 225.5 pixels (95\% CI $[164.2,289.9]$) along the requested axis before normalization or size adjustment.
\clearpage
\section{Separating the Effects of Identity and Wording}
\label{app:wording}

\begin{figure}[h]
\centering
\includegraphics[width=\textwidth]{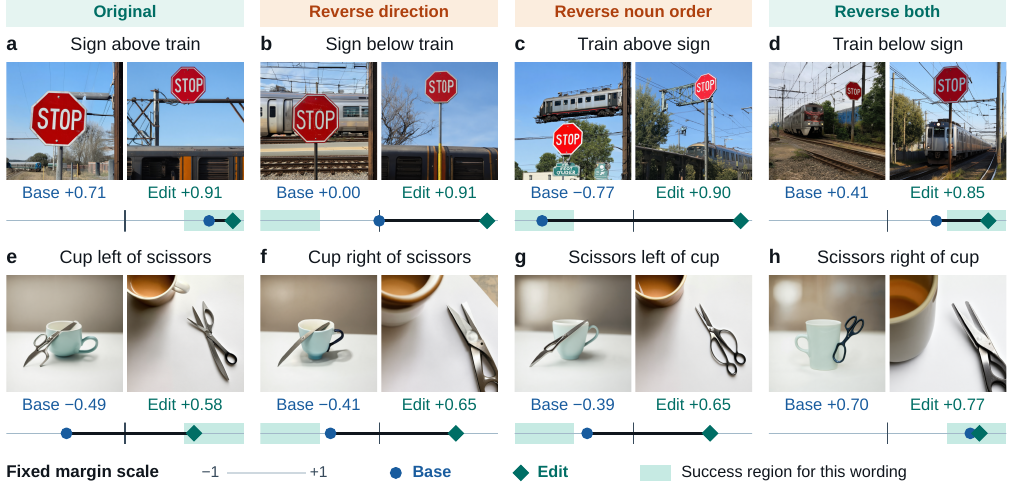}
\caption{\textbf{Consistent spatial shift as the success region changes sides.} Circles and diamonds track margin $G$ before and after the patch-mean exchange, where positive values place the sign above the train \textbf{(a--d)} or the cup left of the scissors \textbf{(e--h)} and the middle two columns request the reverse arrangement. Shown are both pairs with complete detections across all eight images, positive shifts in all four raw offsets, and exchanged margins exceeding $0.5$ in the original frame.}
\label{fig:wording}
\end{figure}

\paragraph{Holding the coordinate frame fixed.}
In \Cref{fig:wording}, we restore the original identity ordering and multiply each wording's internal score by $ND$. Because the four indicator columns $1,N,D,ND$ are mutually orthogonal across wordings, the squared coefficients in \Cref{eq:four} sum to $\|f\|_2^2/4$. On this squared scale, $\beta_0^2-\beta_{ND}^2$ significantly favors shared movement in margin $G$ (Holm $p=.0063$), and the shared term remains dominant when measured on raw pixel offsets over completely detected pairs (\Cref{tab:jointword}).

\begin{table}[h]
\smalltable
\caption{\textbf{Variance decomposition across four wordings (\%).} Squared exchange effects are summed over object pairs in the original identity frame; the bottom two rows restrict to pairs with both objects detected in all four wordings before and after exchange.}
\label{tab:jointword}
\begin{tabular*}{\textwidth}{@{\extracolsep{\fill}}llrrrr@{}}
\toprule
Sample & Measurement & Shared & Noun order & Direction word & Request\\
\midrule
All 64 & Call 1 & $80.2$ & $5.1$ & $8.5$ & $6.2$\\
All 64 & Call 7 & $66.2$ & $9.2$ & $15.4$ & $9.2$\\
All 64 & Call 28 & $56.5$ & $16.2$ & $14.4$ & $12.9$\\
All 64 & Margin & $47.4$ & $21.2$ & $18.5$ & $13.0$\\
\midrule
Complete 20 & Margin & $56.4$ & $22.2$ & $8.8$ & $12.5$\\
Complete 20 & Raw offset & $56.5$ & $21.3$ & $10.5$ & $11.7$\\
\bottomrule
\end{tabular*}
\end{table}

\paragraph{Opposite instructions at a fixed sample.}
Across 128 direction reversals at fixed initial noise over both mention orders, 80 retain detections for both objects: 51 preserve the original order, two tie, and 27 switch order. Among the 24 cases that move into the newly requested direction, nine fail the angle check and 15 fall short after the size correction.

\paragraph{Single-coefficient intervention.}
At fixed mention order ($N=+1$), we verify input hashes and tensor equality at the first denoiser call. Writing $d_+$ and $d_-$ for the responses to raising the noun coefficient under the original and reversed direction words, their half-sum measures common movement ($\beta_0+\beta_N$) while their half-difference measures modulation by the direction word ($\beta_D+\beta_{ND}$), with the reversed prompt evaluated against $G<-0.5$. For $\Delta_P G$, the mean half-sum is $.220\ [.173,.268]$ versus a half-difference of $-.027\ [-.056,.002]$, and the mean product $\mathbb E[d_+d_-]$ equals $.139\ [.092,.189]$. Individually, both responses are positive in 104 pairs, both negative in 23, opposite in sign in 69, and zero in at least one wording in 60. The two confirmatory tests for newly generated reversed prompts compare $\Delta_P G$ and $(\Delta_P-\Delta_R)G$ against zero in a separate Holm family.
\clearpage
\section{Learning and Testing the Noise Direction}
\label{app:local}

\paragraph{Aligning the response and the input.}
For each of the 192 fitting pairs, we orient an $8\times8$ grid so the requested direction increases with column index. Summing each cell's $16\times16$ input sites divided by 16 preserves unit channel variance, while averaging the matching $8\times8$ attention sites gives the aligned contrast; both receive the same double centering.

\paragraph{From a local slope to a spatial prediction.}
For scaled cell sums $Z_{ik}$ before centering and column coordinates $u_k=(l_k-3.5)/2$ ($l_k=0,\ldots,7$), a fitted channel slope $w$ predicts the first-call score as
\begin{equation}
 \widehat S_i(w)=\frac{2}{64}\sum_{k=1}^{64}u_k\, w^\top Z_{ik}.
 \label{eq:linearized}
\end{equation}
The spatial mean cancels because $\sum_k u_k=0$, and centering across the four samples removes prompt-level means. Substituting the normalized noun difference makes $\widehat S_i$ proportional to $C$ in \Cref{eq:input} with an identical positive constant across all pairs.

\paragraph{Separating spatial coordinates from channel choice.}
In \Cref{fig:bridge}(a), we regress local slopes on an unpenalized intercept while progressively adding direction-word vectors, noun differences, or both, with a unit quadratic penalty on all non-intercept terms. For image generation (\Cref{tab:corr} and the intervention), we normalize $v_A-v_B$ alone so that edit norms remain strictly matched across pairs.

\paragraph{Randomization.}
We permute noun directions within the 16 pairs sharing each direction word, keeping all four samples per pair grouped and allowing fixed points, and compare against a second null that samples a fresh orthogonal channel direction per pair and repetition. Empirical $p$ values add one to both numerator and denominator.

\begin{table}[h]
\smalltable
\caption{\textbf{Predicting patch-mean exchanges across wordings.} Across 64 held-out pairs, we correlate the single predicted shift $\Delta C$ with the shared ($\beta_0$) and request-following ($\beta_{ND}$) components of the measured exchange response, with jointly resampled 95\% intervals.}
\label{tab:predictswap}
\begin{tabular*}{\textwidth}{@{\extracolsep{\fill}}lrrr@{}}
\toprule
Response & Shared $\beta_0$ & Request $\beta_{ND}$ & Paired difference\\
\midrule
First-call score & $.474\ [.294,.634]$ & $.037\ [-.231,.244]$ & $.437\ [.209,.733]$\\
Call 7 score & $.352\ [.135,.535]$ & $.213\ [-.005,.419]$ & $.139\ [-.163,.431]$\\
Call 28 score & $.344\ [.088,.559]$ & $.175\ [-.043,.376]$ & $.169\ [-.157,.483]$\\
Image margin & $.222\ [-.050,.468]$ & $.007\ [-.192,.205]$ & $.214\ [-.146,.559]$\\
\bottomrule
\end{tabular*}
\end{table}

\paragraph{Predicting the exchange.}
Because each $16\times16$ cell consists of four $8\times8$ patches, transferring patch means preserves the donor's cell sum before rounding. Using the frozen noun directions, the shared first-call association in \Cref{tab:predictswap} yields a two-sided permutation $p=.0002$, and the correlation gap has a 98.75\% Bonferroni interval of $[.153,.814]$ across four follow-ups.

\paragraph{Replication across seeds and generators.}
We refit noun vectors on the 192 pairs at block 12 of FLUX.1-dev (distilled guidance 3.5, one conditional pass, edits before packing). On the first 32 intervention pairs (eight per direction), we test two fresh samples each under both prompts at $C=\pm2$, alternating control sign in blocks of four pairs and averaging within pairs.

\begin{table}[h]
\smalltable
\caption{\textbf{Replication on two fresh samples per pair.} Effect of raising the noun coefficient at fixed control across 32 pairs. Margin $G$ uses the original axis for both prompts and is averaged across requests within each pair, with 95\% intervals in brackets and Holm-adjusted two-sided paired $t$ tests against zero across models; success uses each prompt's own axis.}
\label{tab:seeds}
\begin{tabular*}{\textwidth}{@{\extracolsep{\fill}}llrrrrrr@{}}
\toprule
Generator & Measure & Original & Reversed & Average & Sample 1 & Sample 2 & $p$\\
\midrule
SD3.5-Medium & $G$ & $.218\ [.054,.394]$ & $.174\ [.054,.306]$ & $.196\ [.083,.312]$ & $.220$ & $.173$ & $.005$\\
FLUX.1-dev & $G$ & $.054\ [-.032,.146]$ & $.093\ [.005,.197]$ & $.074\ [.005,.154]$ & $.084$ & $.064$ & $.069$\\
\midrule
SD3.5-Medium & Success (pp) & $14.06\ [1.56,26.56]$ & $-12.50\ [-25,-1.56]$ & $.78\ [-7.81,9.38]$ & $4.69$ & $-3.13$ & --\\
FLUX.1-dev & Success (pp) & $0\ [-7.81,7.81]$ & $-1.56\ [-12.50,9.38]$ & $-.78\ [-7.03,5.47]$ & $-7.81$ & $6.25$ & --\\
\bottomrule
\end{tabular*}
\end{table}

Across all 32 pairs, the paired model difference in margin shift is $.123\ [.012,.241]$; on pairs detected in all eight images, shifts are $.296$ (15 SD3.5-Medium) and $.159$ (18 FLUX.1-dev). Across four natural FLUX samples on 768 held-out pairs, within-pair correlations with $C$ are $.462\ [.421,.501]$ ($S_1$), $.040\ [-.002,.080]$ ($G$), and $.039\ [-.003,.079]$ ($Y$), since natural samples vary all coordinates while \Cref{tab:seeds} fixes the residual.
\clearpage
\section{Changing One Coefficient and Tracking Both Objects}
\label{app:changes}

\paragraph{Pilot and independent combinations.}
The 64 exchange pairs serve as our pilot (with fresh seeds) to lock the noun dictionary, orthogonal control, edit dose, and test families before generating the 256 unseen pairs. Eight pilot contrasts on $S_1,S_7,G,Y$ share a Holm family with eight decomposition tests; paired comparisons against zero use two-sided $t$ tests, and mixed-cell wins in \Cref{tab:pilot} use an exact two-sided McNemar test over the 68 discordant pairs.

\begin{table}[h]
\smalltable
\caption{\textbf{From pilot to unseen combinations.} Fixed-dose effects averaged over control levels under the original prompt, with pair-level 95\% intervals and mixed-cell wins counting pairs where exactly one image succeeds.}
\label{tab:pilot}
\begin{tabular*}{\textwidth}{@{\extracolsep{\fill}}llrrr@{}}
\toprule
Object pairs & Response & Noun & Control & Difference [95\% CI]\\
\midrule
Pilot (64) & First-call score & $.591$ & $-.013$ & $.605\ [.469,.748]$\\
& Call 7 score & $.905$ & $.089$ & $.816\ [.393,1.248]$\\
& Margin & $.138$ & $.024$ & $.114\ [.013,.214]$\\
& Success (pp) & $8.59$ & $-0.78$ & $9.38\ [-1.56,20.31]$\\
\midrule
New pairs (256) & Both detected (pp) & $.78$ & $-1.17$ & $1.95\ [-3.52,7.81]$\\
& Detected and ordered (pp) & $16.80$ & $0.00$ & $16.80\ [10.16,23.44]$\\
& Signed offset (pixels) & $118.36$ & $4.81$ & $113.54\ [78.35,148.94]$\\
& Mixed-cell wins & $50$ & $18$ & Exact $p=.00013$\\
\midrule
Both detected throughout (149) & Signed offset (pixels) & $148.79$ & $6.89$ & $141.90\ [90.64,193.40]$\\
& Success (pp) & $15.77$ & $3.69$ & $12.08\ [3.92,20.13]$\\
\bottomrule
\end{tabular*}
\end{table}

\begin{table}[h]
\smalltable
\caption{\textbf{Transition breakdown of net success gains.} Across all 256 pairs, rows show outcomes at $(-,+)$ and columns at $(+,-)$, with net counts and shares computed over all 32 net gains.}
\label{tab:crossings}
\begin{tabular*}{\textwidth}{@{\extracolsep{\fill}}lrrrrrr@{}}
\toprule
Starting outcome & Missing & Opposite & Below threshold & Requested & Net & Share\\
\midrule
Missing a detection & $34$ & $3$ & $12$ & $14$ & $8$ & $25.0\%$\\
Opposite & $8$ & $10$ & $11$ & $10$ & $9$ & $28.1\%$\\
Both detected, below threshold & $10$ & $2$ & $48$ & $26$ & $15$ & $46.9\%$\\
Requested & $6$ & $1$ & $11$ & $50$ & -- & --\\
\bottomrule
\end{tabular*}
\end{table}

\paragraph{Pairs with persistent detections.}
Among the 149 pairs where both objects remain detected across all four original settings, direct order switches contribute $10-1=9$ net gains and sub-threshold margins contribute $19-10=9$, whereas including pairs with missing detections shifts these relative shares (\Cref{tab:crossings}).

\paragraph{Center proximity across edits.}
For object centers $a,b$ before an edit and $a',b'$ afterward, we compute the same-name RMS distance $d_{\rm name}=\sqrt{(\|a-a'\|^2+\|b-b'\|^2)/2}$ and the crossed-identity distance $d_{\rm cross}$ obtained by swapping $a'$ and $b'$, normalizing each by the mean separation before and after the edit. Their minimum measures the location change under the better match.

\begin{table}[h]
\smalltable
\caption{\textbf{Center-matching distances across edited images.} Medians over comparisons with both objects detected at both endpoints (pure changes hold the other sign fixed and contribute up to two comparisons per pair). The last three columns count closer crossed matches without a bound and within each tolerance.}
\label{tab:centers}
\begin{tabular*}{\textwidth}{@{\extracolsep{\fill}}lrrrrrrr@{}}
\toprule
Change & Comparisons & Name & Cross & Minimum & Cross closer & $\leq 1/4$ & $\leq 1/2$\\
\midrule
Mixed settings & $169$ & $.448$ & $1.003$ & $.390$ & $42$ & $4$ & $10$\\
\quad Direct reversals only & $11$ & $1.008$ & $.326$ & $.326$ & $11$ & $4$ & $8$\\
Only $P$ & $342$ & $.468$ & $1.002$ & $.402$ & $98$ & $7$ & $22$\\
Only $R$ & $349$ & $.208$ & $1.001$ & $.207$ & $34$ & $2$ & $5$\\
\bottomrule
\end{tabular*}
\end{table}

Direct reversals exhibit median errors of 448 pixels under same-name matching versus 148 pixels under crossed matching (\Cref{tab:centers}). Across the 149 complete pairs, perturbing $P$ raises the rate of closer crossed matches over $R$ by 17.45 pp $[10.62,24.50]$, falling to 4.36 pp $[.93,8.12]$ at half a separation and 1.01 pp $[-1.09,3.27]$ at a quarter, resampling both control levels together.

\paragraph{Numerical checks.}
After bfloat16 rounding, edits along $P$ and $R$ have mean norms 4.09 and 4.10, projections 3.95 and 3.96, and leakage below .004. Original renders use RTX 4090s; under reversal, $\Delta_P G$ is $.263$ on RTX 4090s (80 pairs) and $.240$ on A6000s (176 pairs), and $.239$ vs.\ $.255$ at controls $\pm2$. At thresholds .4 and .6, reversed success contrasts against control are $-15.23$ and $-12.89$ pp.
\clearpage
\section{Natural Coefficients and Reflected Samples}
\label{app:natural}

\begin{figure}[h]
\centering
\includegraphics[width=\textwidth]{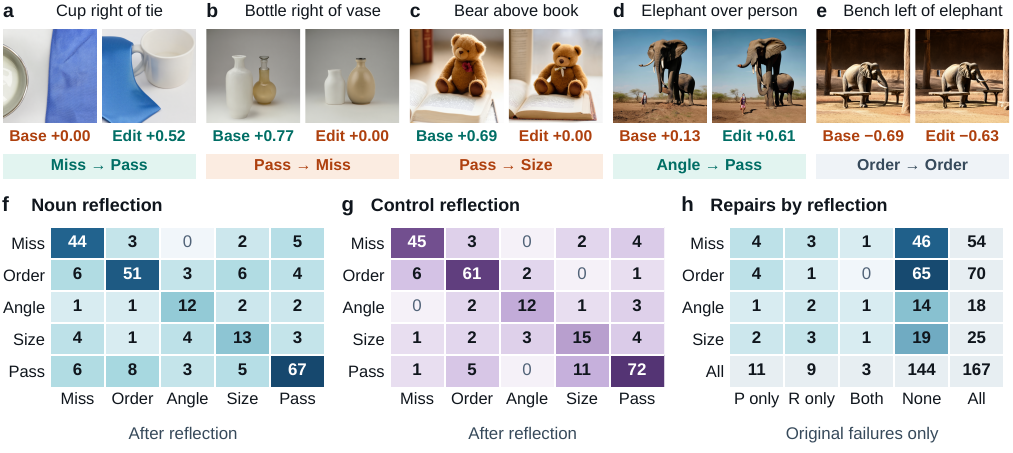}
\caption{\textbf{Outcome transitions under noise reflection.} \textbf{(a--e)} Original samples and noun reflections labeled by margin $G$, showing the first example of each transition in the fixed pair list. \textbf{(f, g)} Transition counts across 256 pairs from initial outcome (rows) to reflected outcome (columns), recording the first failure in sequence: Miss denotes a missing detection, Order includes ties and reversals, and Angle and Size denote insufficient alignment and separation after size adjustment. \textbf{(h)} Repairs among the 167 initial failures, shaded by the square root of counts with totals in gray.}
\label{fig:reflect}
\end{figure}

\paragraph{Sign symmetry under reflection.}
Fix a prompt and unit direction $V$, and write $z=w+cV$ with $w\perp V$ in exact arithmetic. Under an isotropic Gaussian prior, the sign of $c$ is uniform given $(w,|c|)$, so the original sample and its reflection visit the two endpoints $w\pm|c|V$ in random order. Denoting the corresponding responses by $F_+$ and $F_-$, we have
\begin{equation}
 \mathbb E[F(z^{(V)})-F(z)\mid w,|c|]=0,\qquad
 \operatorname{sign}(c)\big[F(z)-F(z^{(V)})\big]=F_+-F_-.
\end{equation}
The first identity governs unconditional reflection of every seed, whereas the second contrasts the two sides of the learned direction; reflecting only negative coefficients therefore yields an expected conditional gain of $(F_+-F_-)/2$, though starting signs need not balance exactly in a finite sample.

\paragraph{Tests for the natural-amplitude comparison.}
We evaluate the four signed contrasts used in the fixed-dose study alongside two differences in mean absolute change (\Cref{tab:absreflect}). For the negative-only policy, unchanged samples retain zero difference; the exact McNemar test conditions on discordant pairs while the paired bootstrap resamples all 256 samples.

\begin{table}[h]
\smalltable
\caption{\textbf{Magnitude of outcome changes under reflection.} Mean absolute changes across 256 original samples (flip rates for binary success), with Holm-adjusted $p$ values for the two absolute contrasts in the six-test family.}
\label{tab:absreflect}
\begin{tabular*}{\textwidth}{@{\extracolsep{\fill}}lrrrc@{}}
\toprule
Measurement & Noun & Control & Difference [95\% CI] & Adjusted $p$\\
\midrule
Margin & $.178$ & $.126$ & $.052\ [.007,.101]$ & $.125$\\
Success (\%) & $14.06$ & $11.33$ & $2.73\ [-2.34,8.20]$ & $.308$\\
\bottomrule
\end{tabular*}
\end{table}

\paragraph{Step lengths and rounding.}
Each unmodified sample runs through the default pipeline and is verified at the transformer input. Because starting projections vary, mean reflection distances are 1.84 along $P$ and 1.71 along $R$. After bfloat16 rounding, 216 noun projections and 223 control projections cross zero; we keep all 256 pairs oriented by their original coefficient, with relative norm differences remaining below $1.6\times10^{-5}$.

\paragraph{Pairs with persistent detections.}
Across the 181 pairs where both objects are detected in all three images, signed margin changes are $+.090$ along $P$ versus $-.025$ along $R$, corresponding to an extra signed offset of 77.95 pixels. \Cref{fig:reflect} further separates crossings of the order threshold from changes in angle or separation.

\end{document}